\documentclass[10pt,twocolumn,letterpaper]{article}
\usepackage[pagenumbers]{cvpr}
\usepackage[T1]{fontenc}
\usepackage{array,tabularx,multirow,colortbl,microtype,pifont}
\usepackage{amsthm}
\usepackage{algorithm}
\usepackage[noend]{algpseudocode}
\usepackage{placeins}
\definecolor{cvprblue}{rgb}{0.21,0.49,0.74}
\usepackage[pagebackref,breaklinks,colorlinks,allcolors=cvprblue]{hyperref}
\hypersetup{pdftitle={ReCo: Reactivating and Consolidating Skill Engrams for Continual Vision-Language-Action Learning},pdfauthor={Xinyuan Yuan, Yangbo Feng, Wandong Zhang, Kailun Yang, Zhao Chen, Yukun Zuo}}

\newif\ifsupp
\supptrue

\newcommand{\method}{ReCo}
\definecolor{sercol}{HTML}{2B7A7A}
\definecolor{faccol}{HTML}{B5426B}
\newcommand{\ser}{SER}
\newcommand{\fac}{FAC}
\newcommand{\sername}{Sparse Engram Reactivation}
\newcommand{\facname}{Fidelity-Aware Consolidation}
\definecolor{oursrow}{rgb}{0.90,0.95,0.95}
\definecolor{gaincol}{rgb}{0.10,0.50,0.30}
\definecolor{losscol}{rgb}{0.75,0.20,0.15}
\definecolor{refgrey}{gray}{0.45}
\newcommand{\sbest}[1]{\underline{#1}}

\newcommand{\pos}[1]{\textcolor{gaincol}{$+$#1}}

\newcommand{\gr}[1]{\textcolor{refgrey}{#1}}
\newcommand{\sg}{\operatorname{sg}}
\newtheorem{proposition}{Proposition}

\def\confName{CVPR}
\def\confYear{2027}
\title{ReCo: Reactivating and Consolidating Skill Engrams\\for Continual Vision-Language-Action Learning}
\author{Xinyuan Yuan\textsuperscript{1}\quad Yangbo Feng\textsuperscript{1}\quad Wandong Zhang\textsuperscript{1}\quad Kailun Yang\textsuperscript{1}\quad Zhao Chen\textsuperscript{1}\quad Yukun Zuo\textsuperscript{1,2}\\
\textsuperscript{1}Hunan University\quad\textsuperscript{2}Research Institute of Hunan University In Chongqing\\[-14pt]
\raisebox{-14pt}[0pt][0pt]{\normalsize\href{https://github.com/HNU-Zlab/ReCo}{\textcolor[rgb]{0,0,0.8}{{\fontencoding{OT1}\fontfamily{cmtt}\selectfont https://github.com/HNU-Zlab/ReCo}}}}}

\begin{document}
\raggedbottom
\maketitle

\begin{abstract}
A robot that learns continually should not only keep its skills but become a better learner with each one.
We study this cumulative skill acquisition in continual vision-language-action (VLA) learning, with a few demonstrations per skill and no stored data.
Modular learners avoid forgetting by freezing each skill in an adapter, but treat adapters as indivisible: new adapters trained from scratch ignore past knowledge, and mixing the fixed outputs of old ones neither adapts them nor bounds model size.
We argue that knowledge should instead be reused at the level of hidden units, as the brain recalls a sparse engram and consolidates it with new experience.
Our \method{} (Reactivation and Consolidation) realizes this with \sername{} (\ser{}), which selects a fixed budget of past and new units through gates that relax sparse subset selection and folds them exactly into a standard adapter, and \facname{} (\fac{}), which trains them jointly and distills the unfolded model when folding raises the held-out loss.
On LIBERO-Long, -Goal, and -Spatial, \method{} attains the highest AUC of all compared methods with near-zero forgetting, surpassing methods that replay past data (mean AUC 84.5 versus at most 71.4): a frozen skill bank can make a policy learn new skills better, not only keep old ones.
\end{abstract}

\section{Introduction}
\label{sec:intro}
Vision-language-action (VLA) models map camera observations and language instructions directly to robot actions, and pretraining on large robot datasets gives them broad perception and control priors~\cite{brohan2022rt1,zitkovich2023rt2,octo2024policy,kim2024openvla,black2024pi0}.
Yet a deployed robot keeps meeting tasks that its pretraining never covered, from a new kitchen appliance to a new assembly step, and must learn them from a few demonstrations.
Fine-tuning the policy on each new task, however, overwrites the weights that encode earlier skills, so the robot forgets what it had learned~\cite{kirkpatrick2016ewc}.
Continual VLA learning therefore asks a policy to learn tasks one after another, without the data of earlier tasks, while still executing every skill it has acquired~\cite{liu2023libero}.
Yet not forgetting is only half of the goal: a robot that learns continually should also become a better learner with each skill, building every new skill on all earlier ones.
We call this goal \emph{cumulative skill acquisition}.

\begin{figure}[t]
\centering
\includegraphics[width=\columnwidth]{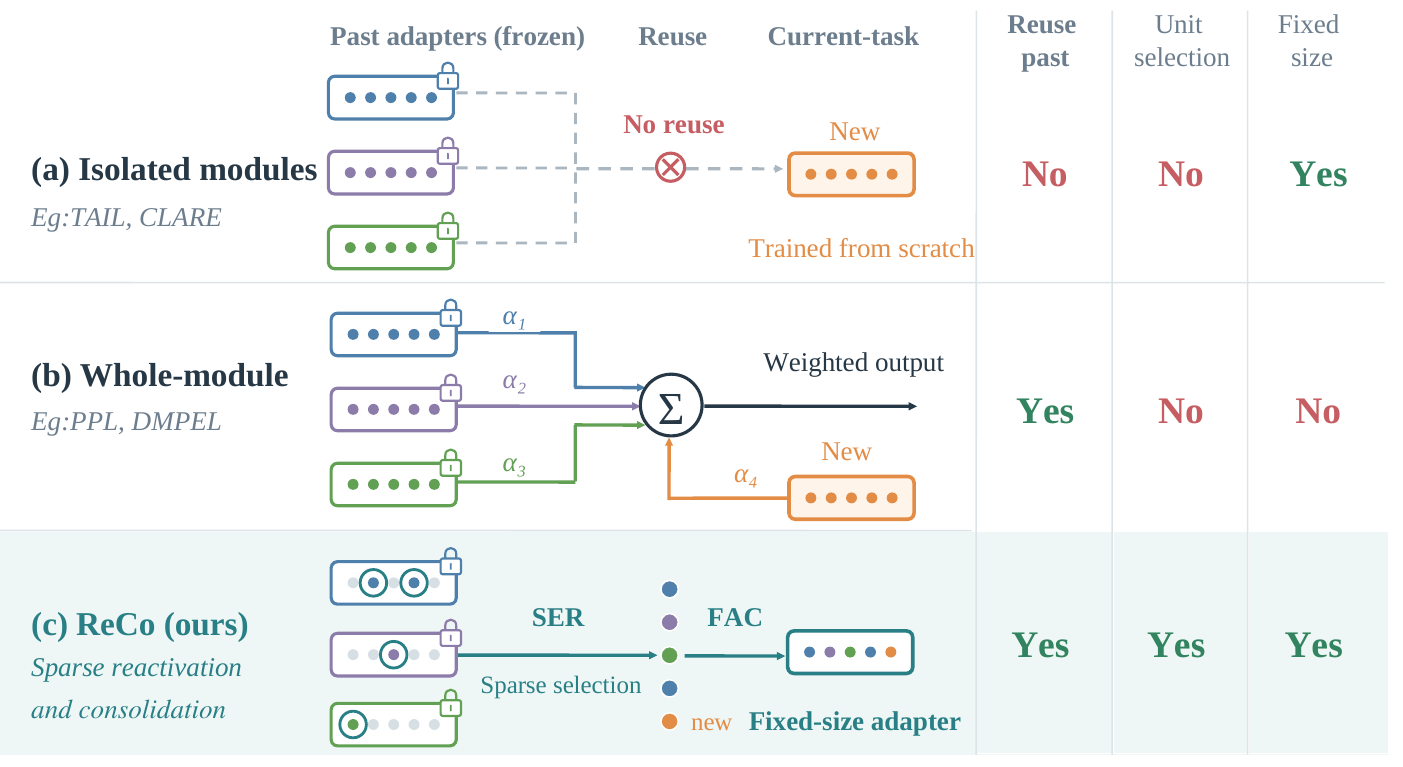}
\caption{\textbf{Three ways to learn a new skill on a frozen adapter bank.} (a)~Isolated modules train a fresh adapter per task, so useful units inside past adapters stay locked. (b)~Whole-module mixing combines the fixed outputs of entire modules, and the active model grows with the task count $k$. (c)~\method{} reactivates a sparse set of units across all past adapters (\ser{}) and consolidates them with new units into one adapter of standard width $H$ (\fac{}). Dot colors mark the source adapter of each hidden unit.}
\label{fig:teaser}
\end{figure}

Existing continual VLA methods follow two strategies, and both treat past skills as something to protect rather than to build on.
Rehearsal methods replay stored demonstrations~\cite{chaudhry2019tiny}, latents~\cite{yu2026mlr}, or buffers~\cite{wu2025stellar,he2026lifelongvla}, and reinforcement-learning variants constrain policy updates~\cite{zeng2026crlvla,hu2026simple}; both update weights shared by all skills, so retention relies on careful updates or on stored data, often ruled out by privacy.
Modular methods instead freeze the policy and keep a growing bank of adapters, prompts, or experts, but treat these modules as indivisible.
Isolated learners such as TAIL~\cite{liu2024tail} and CLARE~\cite{romer2026clare} train a fresh adapter per task (\cref{fig:teaser}a), so they ignore past knowledge and learn new long-horizon tasks less successfully than naive fine-tuning~\cite{romer2026clare}.
Mixing learners such as PPL~\cite{yao2025ppl} and DMPEL~\cite{lei2025dmpel} combine the fixed outputs of frozen prompts or experts with new parameters (\cref{fig:teaser}b), so they neither adapt old knowledge to the new skill nor bound the active model.

Turning past skills into a foundation for new ones calls for a different kind of reuse, because the knowledge a new skill can use is scattered: only a few hidden units of a past adapter, such as units that detect a drawer handle, may serve it.
Past knowledge should therefore be reused at the level of hidden units, as the brain recalls a sparse ensemble of neurons, the engram, and consolidates it with new experience~\cite{josselyn2020engrams,mcclelland1995cls}.
This requires \textbf{(R1)} \emph{sparse reactivation}: every unit of every past adapter should be a candidate, competing with the others for a fixed budget, as neurons compete to join an engram, and judged on demonstrations it was not fitted to.
It also requires \textbf{(R2)} \emph{faithful consolidation}: reactivated units should be trained jointly with new ones into a policy of the original size, as new learning is fast when assimilated into an existing schema~\cite{tse2007schemas}, and the held-out loss this adds tells whether the compact policy needs refinement or should relearn the uncondensed function.

Based on this insight, we present \method{} (Reactivation and Consolidation), with \sername{} (\textbf{\ser{}}) for sparse reactivation and \facname{} (\textbf{\fac{}}) for faithful consolidation (\cref{fig:teaser}c).
\ser{} pools the hidden units of all past adapters, which we call skill engrams, with new units, learns budgeted gates that relax the choice of exactly $H$ units and are scored on held-out trajectories, and folds the strongest units exactly into one standard adapter.
\fac{} measures the folding gap, the held-out loss added by dropping the unselected units, trains reactivated and new units jointly, and, when the gap is large, also distills the expanded model, the gated model before folding.
\method{} thus turns the adapter bank from an archive of past skills into a foundation for new ones: unlike isolated learners, each new adapter builds on the whole bank, and unlike mixing learners, old knowledge is adapted to the new skill while the deployed model never grows.

\begin{figure*}[t]
\centering
\includegraphics[width=\textwidth]{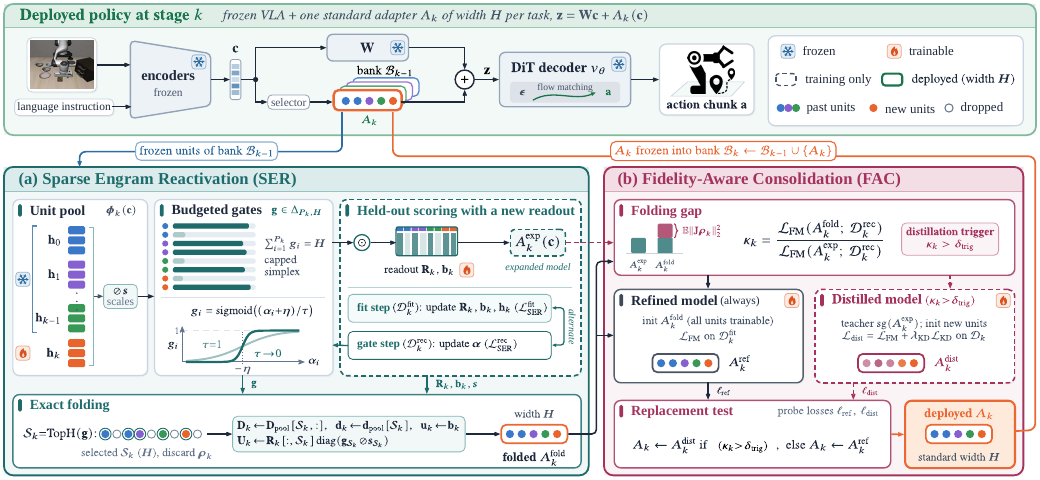}
\caption{\textbf{Overview of \method{} at stage $k$.} \method{} turns the frozen adapter bank into a foundation for each new skill. \emph{Top:} the deployed policy is a frozen VLA with one standard adapter $A_k$ of width $H$ per task, added to the frozen layer $\mathbf{W}$. (a)~\sername{} pools the frozen units $\mathbf{h}_0,\ldots,\mathbf{h}_{k-1}$ of the bank with new units $\mathbf{h}_k$, learns budgeted gates $\mathbf{g}$ whose logits are scored on $\mathcal{D}_k^{\mathrm{rec}}$ through a new readout $\mathbf{R}_k$, and folds the units $\mathcal{S}_k=\mathrm{TopH}(\mathbf{g})$ exactly into the folded model $A_k^{\mathrm{fold}}$. (b)~\facname{} measures the folding gap $\kappa_k$, always refines $A_k^{\mathrm{fold}}$ into $A_k^{\mathrm{ref}}$, and, if $\kappa_k>\delta_{\mathrm{trig}}$, also distills the expanded model $A_k^{\mathrm{exp}}$ into $A_k^{\mathrm{dist}}$, which is deployed only if it passes the replacement test. Dashed components exist only during training.}
\label{fig:method}
\end{figure*}

Our contributions are summarized as follows:
\begin{itemize}
\item We identify cumulative skill acquisition, in which a continual VLA learner should become better with each skill, and argue that it requires reusing knowledge at the level of hidden units rather than whole modules.
\item We propose \method{}, whose \ser{} reactivates units through budgeted gates, which we prove to be the unique entropy-smoothed relaxation of sparse subset selection, and whose \fac{} uses the folding gap to consolidate them faithfully into a standard-size adapter.
\item On LIBERO-Long, -Goal, and -Spatial, \method{} attains the highest AUC of all compared methods with near-zero forgetting, surpassing methods that replay past data (mean AUC 84.5 versus at most 71.4) and learning new skills better than CLARE with the same 3.16M-parameter adapter.
\end{itemize}

\section{Related Work}
\label{sec:related}
Our work relates to vision-language-action models, continual learning, and continual learning for VLA models.

\paragraph{Vision-language-action models.}
VLA models map observations and instructions to robot actions with one pretrained network. Token-based models such as RT-1~\cite{brohan2022rt1}, RT-2~\cite{zitkovich2023rt2}, and OpenVLA~\cite{kim2024openvla} decode discretized actions, while ACT~\cite{zhao2023act}, Diffusion Policy~\cite{chi2023diffusionpolicy}, Octo~\cite{octo2024policy}, $\pi_0$~\cite{black2024pi0}, and RDT-1B~\cite{liu2025rdt} generate continuous action chunks with conditional VAEs, diffusion, or flow matching~\cite{lipman2023flowmatching}. New tasks are usually added by full fine-tuning or by parameter-efficient updates such as LoRA~\cite{hu2021lora}, which adapt weights shared by all skills. However, such adaptation optimizes only the current task, so earlier skills are overwritten when tasks arrive in sequence~\cite{kirkpatrick2016ewc}. \method{} instead keeps a flow-based DiT policy~\cite{peebles2022dit} frozen and learns only standard adapters.

\paragraph{Continual learning.}
The goal is to learn tasks in sequence without forgetting, and methods are commonly grouped into regularization, rehearsal, and parameter isolation. EWC~\cite{kirkpatrick2016ewc}, GEM~\cite{lopezpaz2017gem}, and DER~\cite{buzzega2020der} update shared weights under penalties or with stored samples. Isolation methods freeze per-task parameters: PackNet~\cite{mallya2018packnet} reserves pruned weights, while Progressive Networks~\cite{rusu2016progressive} and Learn to Grow~\cite{li2019learntogrow} add capacity and transfer old features through lateral connections or searched layer reuse. With pretrained backbones, L2P~\cite{wang2022l2p}, DualPrompt~\cite{wang2022dualprompt}, and CODA-Prompt~\cite{smith2023codaprompt} learn prompt pools, O-LoRA~\cite{wang2023olora} and InfLoRA~\cite{liang2024inflora} learn low-rank updates outside old subspaces, and AdapterFusion~\cite{pfeiffer2021adapterfusion} attends over adapter outputs. However, these methods either update parameters shared by all tasks or reuse past parameters only whole, as fixed layers, prompts, or module outputs, so reuse remains restricted to coarse modules. \method{} reuses individual hidden units of past adapters and consolidates them with new ones.

\paragraph{Continual learning for VLA models.}
Continual VLA learning acquires manipulation skills in sequence, commonly on the LIBERO benchmark~\cite{liu2023libero}. Rehearsal methods replay demonstrations~\cite{chaudhry2019tiny}, multimodal latents~\cite{yu2026mlr}, or small buffers~\cite{wu2025stellar,he2026lifelongvla}, and reinforcement-learning variants constrain policy updates~\cite{zeng2026crlvla,hu2026simple}; they update weights shared by all skills, so retention relies on stored data or stable updates. Modular methods instead keep knowledge in growing banks. Isolated learners train and select whole modules: TAIL~\cite{liu2024tail} trains task adapters, IsCiL~\cite{lee2024iscil} retrieves skill adapters through prototypes, LOTUS~\cite{wan2024lotus} composes discovered skills, and CLARE~\cite{romer2026clare} expands adapters with novel features and routes among them with autoencoder discriminators. Mixing learners combine the fixed outputs of several modules: SDP~\cite{wang2024sdp} activates sparse experts, PPL~\cite{yao2025ppl} appends primitive prompts, and DMPEL~\cite{lei2025dmpel} mixes a growing library of low-rank experts. However, both treat modules as indivisible, either leaving past knowledge unused or mixing it without adapting it to the new skill. \method{} keeps CLARE's bank and selector but reactivates single units across all past adapters and consolidates them into one adapter of the original size.

\section{Method}
\label{sec:method}

\subsection{Problem Definition and Overview}
\label{sec:formulation}
\paragraph{Task.}
A VLA policy learns manipulation tasks $\mathcal{T}_0,\ldots,\mathcal{T}_{N-1}$ in sequence. At stage $k$ only the demonstrations $\mathcal{D}_k$ of $\mathcal{T}_k$ are available, earlier data are not stored, and every earlier task must still be executed. A training sample pairs a condition $\mathbf{c}$, which encodes the camera observations, robot state, and language instruction, with an expert action chunk $\mathbf{a}$.

\paragraph{Policy and adapters.}
The policy is a frozen pretrained VLA whose encoders fuse the inputs into $\mathbf{c}\in\mathbb{R}^{d_c}$ and whose diffusion transformer (DiT)~\cite{peebles2022dit} predicts a velocity field $v_\theta$ that transports noise to actions by flow matching~\cite{lipman2023flowmatching}.
Following CLARE~\cite{romer2026clare}, the knowledge of task $\mathcal{T}_k$ is stored in an adapter $A_k$ that runs in parallel with a frozen linear layer $\mathbf{W}$ of the policy, $\mathbf{z}=\mathbf{W}\mathbf{c}+A_k(\mathbf{c})$. A standard adapter of width $H$ computes
\begin{equation}
\label{eq:adapter}
A_k(\mathbf{c})=\mathbf{U}_k\,\mathbf{h}_k(\mathbf{c})+\mathbf{u}_k,\qquad \mathbf{h}_k(\mathbf{c})=\sigma(\mathbf{D}_k\mathbf{c}+\mathbf{d}_k),
\end{equation}
where each row of $(\mathbf{D}_k,\mathbf{d}_k)$ defines one hidden unit, a nonlinear feature of the condition, $\sigma$ is ReLU, and $(\mathbf{U}_k,\mathbf{u}_k)$ maps the $H$ unit activations $\mathbf{h}_k$ to the residual $A_k(\mathbf{c})\in\mathbb{R}^{d_z}$.
An adapter $A$ is trained with the flow-matching objective of the policy,
\begin{equation}
\label{eq:fm}
\mathcal{L}_{\mathrm{FM}}(A;\mathcal{D})=\mathbb{E}\big\|v_\theta(\mathbf{a}_t,t,\mathbf{c};A)-(\mathbf{a}-\boldsymbol{\epsilon})\big\|_2^2,
\end{equation}
where the expectation is over $(\mathbf{c},\mathbf{a})\sim\mathcal{D}$, $\boldsymbol{\epsilon}\sim\mathcal{N}(\mathbf{0},\mathbf{I})$, and $t\sim\mathcal{U}[0,1]$, and $\mathbf{a}_t=(1-t)\boldsymbol{\epsilon}+t\mathbf{a}$ is the noisy action chunk.
After stage $k$, $A_k$ is frozen into the bank $\mathcal{B}_k=\{A_0,\ldots,A_k\}$, and at execution CLARE's selector activates the adapter whose autoencoder discriminator best reconstructs the input features~\cite{romer2026clare}.

\paragraph{Goal and overview.}
If each $A_k$ is trained from scratch, the bank is an archive of past skills rather than a foundation for new ones, and neither sparse reactivation (R1) nor faithful consolidation (R2) is addressed.
Cumulative skill acquisition instead asks $A_k$ to build on the frozen bank $\mathcal{B}_{k-1}$ from $\mathcal{D}_k$ alone, without altering $\mathcal{B}_{k-1}$ and while keeping the form of \cref{eq:adapter}.
Both modules use a trajectory-level split of $\mathcal{D}_k$ into a fitting set $\mathcal{D}_k^{\mathrm{fit}}$ and a held-out set $\mathcal{D}_k^{\mathrm{rec}}$.
\ser{} (\cref{sec:ser}) selects $H$ units from the bank and from new units through an \emph{expanded} model $A_k^{\mathrm{exp}}$ and folds them exactly into a \emph{folded} standard adapter $A_k^{\mathrm{fold}}$.
\fac{} (\cref{sec:fac}) measures what folding costs and turns $A_k^{\mathrm{fold}}$ into a \emph{refined} model $A_k^{\mathrm{ref}}$, or $A_k^{\mathrm{exp}}$ into a \emph{distilled} model $A_k^{\mathrm{dist}}$, one of which is deployed as $A_k$ (\cref{fig:method}). Only these two candidates can be deployed, and both have width $H$.

\subsection{Sparse Engram Reactivation}
\label{sec:ser}
\ser{} closes the sparse-reactivation gap. It takes the condition $\mathbf{c}$, the frozen units of $\mathcal{B}_{k-1}$, and $H$ new trainable units, and outputs a reactivated set $\mathcal{S}_k$ with its folded adapter $A_k^{\mathrm{fold}}$ in four steps: building a comparable unit pool, assigning budgeted gates, scoring them on held-out data through a new readout, and folding the selected units exactly.

\paragraph{Unit pool.}
Every hidden unit of every past adapter, a skill engram, is a candidate, together with the new units.
To make units of different adapters comparable, \ser{} stacks all candidate activations and matches their scales,
\begin{equation}
\label{eq:pool}
\boldsymbol{\phi}_k(\mathbf{c})=\big[\mathbf{h}_0(\mathbf{c});\ldots;\mathbf{h}_{k-1}(\mathbf{c});\mathbf{h}_k(\mathbf{c})\big]\oslash\mathbf{s}\in\mathbb{R}^{P_k},
\end{equation}
where $\mathbf{h}_0,\ldots,\mathbf{h}_{k-1}$ are the frozen units of past adapters, $\mathbf{h}_k$ holds the new units, $P_k=(k+1)H$ is the pool size, and $\oslash$ divides each unit by its root-mean-square activation $s_i$, estimated once on $\mathcal{D}_k$.
Since all units read the same condition, calibrated units differ only in what they detect, not in how strongly they respond.

\paragraph{Budgeted gates.}
Ideally, the task keeps exactly $H$ of the $P_k$ units, those whose features minimize its loss:
\begin{equation}
\label{eq:subset}
\min_{\mathbf{g}\in\{0,1\}^{P_k},\ \mathbf{1}^{\top}\mathbf{g}=H}\ \mathcal{L}_{\mathrm{FM}}\big(\mathbf{g}\odot\boldsymbol{\phi}_k\big).
\end{equation}
However, this problem is combinatorial and provides no gradient.
Its convex hull is the capped simplex $\Delta_{P_k,H}=\{\mathbf{g}\in[0,1]^{P_k}:\mathbf{1}^{\top}\mathbf{g}=H\}$, the $\ell_1$ relaxation of the cardinality constraint~\cite{tibshirani1996lasso,louizos2018l0}.
Therefore, each candidate $i$ receives a trainable logit $\alpha_i$, and the gates are the entropy-smoothed maximizer of $\boldsymbol{\alpha}^{\top}\mathbf{g}$ over $\Delta_{P_k,H}$~\cite{amos2019lml},
\begin{equation}
\label{eq:gate}
g_i=\mathrm{sigmoid}\big((\alpha_i+\eta)/\tau\big),\qquad \textstyle\sum_{i=1}^{P_k}g_i=H,
\end{equation}
where $\tau$ is a temperature and $\eta$, shared by all candidates, is the multiplier that keeps the gates on the budget, obtained by a few differentiable Newton steps.
Raising one gate lowers all others, so reactivation becomes a competition among the units of all adapters rather than a choice of one adapter, and the gates are task-level scalars rather than per-sample routing weights.

\begin{proposition}[Budgeted gates relax sparse selection]
\label{prop:gates}
For $0<H<P_k$ and $\tau>0$, \cref{eq:gate} is the unique maximizer of $\boldsymbol{\alpha}^{\top}\mathbf{g}+\tau\sum_i\mathcal{H}(g_i)$ over $\Delta_{P_k,H}$, where $\mathcal{H}$ is the binary entropy. For every $\tau$, $\mathrm{TopH}(\mathbf{g})=\mathrm{TopH}(\boldsymbol{\alpha})$. As $\tau\to\infty$, $g_i\to H/P_k$; as $\tau\to0$, $\mathbf{g}$ tends to the indicator of $\mathrm{TopH}(\boldsymbol{\alpha})$ when the $H$th and $(H{+}1)$th logits differ.
\end{proposition}
\emph{Proof sketch.} The objective is strictly concave and its entropy gradient diverges at $0$ and $1$, so the unique maximizer is interior, and stationarity of the Lagrangian with multiplier $\eta$ gives \cref{eq:gate}. Because the sigmoid is increasing and $\eta$ is shared, the gates are ordered as the logits; the limits follow from the dominance of the entropy ($\tau\to\infty$) or the linear term ($\tau\to0$).\hfill$\square$

\Cref{prop:gates} places \ser{} on a path from uniform reactivation of all units to exact sparse selection, a vertex of $\Delta_{P_k,H}$. Annealing $\tau$ moves along this path while keeping gradients, and since the ranking never depends on $\tau$, the set kept at folding is the one the logits have learned. Because $\tau$ stays positive, however, dropped units retain small gates, which is why consolidation must check its fidelity (\cref{sec:fac}).

\paragraph{Held-out scoring with a new readout.}
A gate can only be judged by what its unit does for the new task, but the output weights of a past unit were trained to drive another task.
\ser{} therefore scores the pool through a new readout, which defines the expanded model, \ie, the gated model before folding,
\begin{equation}
\label{eq:readout}
A_k^{\mathrm{exp}}(\mathbf{c})=\mathbf{R}_k\big(\mathbf{g}\odot\boldsymbol{\phi}_k(\mathbf{c})\big)+\mathbf{b}_k,
\end{equation}
where $\mathbf{R}_k\in\mathbb{R}^{d_z\times P_k}$ is initialized from the output weights of the source adapters, $\mathbf{b}_k$ is a bias, and $\odot$ is the elementwise product.
To favor knowledge that generalizes over knowledge that merely fits, the readout, bias, and new units are fitted on $\mathcal{D}_k^{\mathrm{fit}}$, whereas the logits are learned only on $\mathcal{D}_k^{\mathrm{rec}}$:
\begin{equation}
\label{eq:lser}
\begin{aligned}
\mathcal{L}_{\mathrm{SER}}^{\mathrm{fit}}&=\mathcal{L}_{\mathrm{FM}}(A_k^{\mathrm{exp}};\mathcal{D}_k^{\mathrm{fit}})+\lambda_r\mathcal{L}_{\mathrm{read}},\\
\mathcal{L}_{\mathrm{SER}}^{\mathrm{rec}}&=\mathcal{L}_{\mathrm{FM}}(A_k^{\mathrm{exp}};\mathcal{D}_k^{\mathrm{rec}})+\lambda_b\mathcal{L}_{\mathrm{bud}}+\lambda_p\mathcal{L}_{\mathrm{pol}},
\end{aligned}
\end{equation}
where $\mathcal{L}_{\mathrm{read}}=\frac{1}{P_k}\sum_{i}(\|\mathbf{r}_i\|_2/\nu_i-1)^2$ holds each readout column $\mathbf{r}_i$ near its initial norm $\nu_i$, so that the readout cannot compensate for small gates and the gates remain a faithful score; $\mathcal{L}_{\mathrm{bud}}=(\mathbf{1}^{\top}\mathbf{g}/H-1)^2$ reinforces the budget against the finite Newton steps; and $\mathcal{L}_{\mathrm{pol}}=\frac{1}{P_k}\mathbf{g}^{\top}(\mathbf{1}-\mathbf{g})$, switched on while $\tau$ is annealed, pushes the gates toward the vertices of $\Delta_{P_k,H}$.
The two objectives are minimized alternately, a first-order scheme for this bilevel selection~\cite{liu2019darts}.

\paragraph{Exact folding.}
Gates and scales act on individual units, so the contribution of the selected set $\mathcal{S}_k=\mathrm{TopH}(\mathbf{g})$, the $H$ largest gates, is itself a standard adapter:
\begin{equation}
\label{eq:fold}
\begin{aligned}
\mathbf{D}_k&\leftarrow\mathbf{D}_{\mathrm{pool}}[\mathcal{S}_k,:],\quad \mathbf{d}_k\leftarrow\mathbf{d}_{\mathrm{pool}}[\mathcal{S}_k],\quad \mathbf{u}_k\leftarrow\mathbf{b}_k,\\
\mathbf{U}_k&\leftarrow\mathbf{R}_k[:,\mathcal{S}_k]\,\mathrm{diag}(\mathbf{g}_{\mathcal{S}_k}\oslash\mathbf{s}_{\mathcal{S}_k}),
\end{aligned}
\end{equation}
where $\mathbf{D}_{\mathrm{pool}}$ and $\mathbf{d}_{\mathrm{pool}}$ stack the generators of all candidates.
The resulting folded model $A_k^{\mathrm{fold}}$ reproduces the contribution of the selected units exactly but discards the remainder $\boldsymbol{\rho}_k(\mathbf{c})=\sum_{i\notin\mathcal{S}_k}g_i\phi_i(\mathbf{c})\mathbf{r}_i$, so it need not match $A_k^{\mathrm{exp}}$. \ser{} passes both models to \fac{}.

\subsection{Fidelity-Aware Consolidation}
\label{sec:fac}
\fac{} closes the faithful-consolidation gap. It takes $A_k^{\mathrm{exp}}$ and $A_k^{\mathrm{fold}}$ and outputs one deployed adapter of width $H$ in three steps: measuring the folding gap, training the refined and possibly the distilled candidate, and choosing between them with an offline replacement test.

\paragraph{Folding gap.}
To decide how much consolidation must recover, \fac{} first measures, before any post-folding training,
\begin{equation}
\label{eq:gap}
\kappa_k=\frac{\mathcal{L}_{\mathrm{FM}}(A_k^{\mathrm{fold}};\mathcal{D}_k^{\mathrm{rec}})}{\mathcal{L}_{\mathrm{FM}}(A_k^{\mathrm{exp}};\mathcal{D}_k^{\mathrm{rec}})}.
\end{equation}
Both losses use the same probe batches, flow noise, and times, so $\kappa_k-1$ is the relative increase in held-out flow-matching loss caused by folding; it is an offline quantity, not a change in task success.

\begin{proposition}[Folding gap]
\label{prop:gap}
Let $\mathbf{J}$ be the Jacobian of $v_\theta$ with respect to the adapter output at $A_k^{\mathrm{exp}}$, and let the readout be stationary for $\mathcal{L}_{\mathrm{FM}}$, \ie, $\partial\mathcal{L}_{\mathrm{FM}}/\partial\mathbf{r}_i=\mathbf{0}$ for all $i$, neglecting $\lambda_r$. To first order in $\boldsymbol{\rho}_k$,
\begin{equation}
\label{eq:prop-gap}
\mathcal{L}_{\mathrm{FM}}(A_k^{\mathrm{fold}})=\mathcal{L}_{\mathrm{FM}}(A_k^{\mathrm{exp}})+\mathbb{E}\|\mathbf{J}\boldsymbol{\rho}_k\|_2^2,
\end{equation}
and the gradient of $\mathcal{L}_{\mathrm{FM}}$ with respect to the $j$th column of $\mathbf{U}_k$ at the fold is $-2\,\mathbb{E}\big[h_j\,\mathbf{J}^{\top}\mathbf{J}\boldsymbol{\rho}_k\big]$.
\end{proposition}
\emph{Proof sketch.} Since $A_k^{\mathrm{fold}}=A_k^{\mathrm{exp}}-\boldsymbol{\rho}_k$, linearizing $v_\theta$ turns the residual $\mathbf{e}$ of $A_k^{\mathrm{exp}}$ into $\mathbf{e}-\mathbf{J}\boldsymbol{\rho}_k$. The cross term $-2\,\mathbb{E}\langle\mathbf{e},\mathbf{J}\boldsymbol{\rho}_k\rangle$ is a weighted sum of readout gradients of dropped units and vanishes at stationarity; the same argument for a kept unit leaves only the $\boldsymbol{\rho}_k$ term in its gradient.\hfill$\square$

Under these local assumptions, $\kappa_k-1$ approximates the relative loss of discarding $\boldsymbol{\rho}_k$, and the gradient at the fold shows that refinement must rebuild the dropped function with the kept units alone. Measured on held-out data, $\kappa_k$ additionally reflects how well the expanded model generalizes.

\paragraph{Refined model.}
\fac{} always refines the folded model with $\mathcal{L}_{\mathrm{FM}}$ on $\mathcal{D}_k^{\mathrm{fit}}$, yielding $A_k^{\mathrm{ref}}$. All parameters of this standard adapter are trainable, including the copied historical generators, while the original adapters in $\mathcal{B}_{k-1}$ stay frozen.

\paragraph{Distilled model.}
When $\kappa_k>\delta_{\mathrm{trig}}$, refinement must rebuild a large dropped contribution from few demonstrations. \fac{} then additionally trains a distilled model $A_k^{\mathrm{dist}}$ on all of $\mathcal{D}_k$ with the frozen expanded model as teacher~\cite{hinton2015distilling}, because its prediction still contains $\boldsymbol{\rho}_k$.
However, initializing the student from $A_k^{\mathrm{fold}}$ or $A_k^{\mathrm{ref}}$ would inherit the truncation of folding.
Therefore, the student starts from the new units learned during \ser{} together with their own output weights, which stay frozen during \ser{} and are distinct from the readout, and minimizes
\begin{equation}
\label{eq:kd}
\begin{aligned}
\mathcal{L}_{\mathrm{KD}}&=\mathbb{E}\,\mathrm{mean}\big[M\odot\big(v_\theta(\cdot;A_k^{\mathrm{dist}})-\sg\big(v_\theta(\cdot;A_k^{\mathrm{exp}})\big)\big)^2\big],\\
\mathcal{L}_{\mathrm{dist}}&=\mathcal{L}_{\mathrm{FM}}(A_k^{\mathrm{dist}};\mathcal{D}_k)+\lambda_{\mathrm{KD}}\mathcal{L}_{\mathrm{KD}},
\end{aligned}
\end{equation}
where teacher and student receive identical noisy actions, times, and conditions, $\sg(\cdot)$ stops the gradient, $M$ masks padded action positions, and the mean runs over the masked tensor.
Distillation thus transfers the complete expanded prediction rather than copying the selected units.

\paragraph{Replacement test.}
Let $\ell_{\mathrm{ref}}$ and $\ell_{\mathrm{dist}}$ be the final flow-matching losses of the two candidates on the same probe batches. The distilled model replaces the refined one only if $\ell_{\mathrm{dist}}<\delta_{\mathrm{keep}}\,\ell_{\mathrm{ref}}$ with $\delta_{\mathrm{keep}}<1$, that is, only for a clear relative loss reduction; otherwise $A_k=A_k^{\mathrm{ref}}$, so triggering distillation does not imply deploying it.
This probe is an offline selection criterion rather than a held-out test, since distillation trains on all of $\mathcal{D}_k$, and closed-loop success is never used for selection.

\subsection{Overall Objective, Training, and Inference}
\label{sec:objective}
\ser{} minimizes $\mathcal{L}_{\mathrm{SER}}=\mathcal{L}_{\mathrm{SER}}^{\mathrm{fit}}+\mathcal{L}_{\mathrm{SER}}^{\mathrm{rec}}$ by alternating fit steps, which update the new generators, readout, and bias, with gate steps, which update only the logits. \fac{} then trains $A_k^{\mathrm{ref}}$ with $\mathcal{L}_{\mathrm{FM}}$ and, if triggered, $A_k^{\mathrm{dist}}$ with $\mathcal{L}_{\mathrm{dist}}$. The pretrained policy and the bank remain frozen throughout. The full training procedure, including the separate distillation trigger and deployment decision, is given in \cref{alg:reco} of the supplementary material.

\paragraph{Inference.}
The expanded model, gates, readout, scales, and teacher are discarded after training. The bank stores one standard adapter per task, the selector activates one adapter per input as in CLARE, and the deployed cost equals that of a single adapter of width $H$.

\section{Experiments}
\label{sec:exp}

\begin{table*}[t]
\caption{\textbf{Comparison on three LIBERO suites.} \method{} attains the highest AUC on every suite without replaying past data and surpasses every replay-based method, while forgetting nothing. \textbf{Bold} and \underline{underline} mark the best and second best within each regime. AUC is a success rate (\%), NBT measures forgetting, and Mean averages the three suites.}
\label{tab:main}

\centering
\small
\setlength{\tabcolsep}{4pt}
\renewcommand{\arraystretch}{1.08}
\begin{tabularx}{\textwidth}{l*{8}{>{\centering\arraybackslash}X}}
\toprule
\multirow{2}{*}{Method} & \multicolumn{2}{c}{LIBERO-Long} & \multicolumn{2}{c}{LIBERO-Goal} & \multicolumn{2}{c}{LIBERO-Spatial} & \multicolumn{2}{c}{Mean} \\
\cmidrule(lr){2-3}\cmidrule(lr){4-5}\cmidrule(lr){6-7}\cmidrule(l){8-9}
 & AUC$\uparrow$ & NBT$\downarrow$ & AUC$\uparrow$ & NBT$\downarrow$ & AUC$\uparrow$ & NBT$\downarrow$ & AUC$\uparrow$ & NBT$\downarrow$ \\
\midrule
\multicolumn{9}{l}{\textit{\gr{Reference regime: replay of past data}}} \\
\gr{ER~\cite{chaudhry2019tiny}} & \gr{\textbf{60.5}} & \gr{22.7} & \gr{76.0} & \gr{25.1} & \gr{\textbf{77.6}} & \gr{\sbest{20.9}} & \gr{\textbf{71.4}} & \gr{\sbest{22.9}} \\
\gr{LOTUS~\cite{wan2024lotus}} & \gr{52.9} & \gr{\textbf{$-$7.2}} & \gr{56.0} & \gr{30.0} & \gr{--} & \gr{--} & \gr{--} & \gr{--} \\
\gr{DMPEL~\cite{lei2025dmpel}} & \gr{\sbest{58.0}} & \gr{\sbest{7.0}} & \gr{\textbf{78.0}} & \gr{\textbf{0.0}} & \gr{\sbest{70.0}} & \gr{\textbf{3.0}} & \gr{\sbest{68.7}} & \gr{\textbf{3.3}} \\
\gr{MLR~\cite{yu2026mlr}} & \gr{--} & \gr{--} & \gr{\sbest{77.2}} & \gr{\sbest{6.9}} & \gr{--} & \gr{--} & \gr{--} & \gr{--} \\
\midrule
\multicolumn{9}{l}{\textit{Standard regime: no replay}} \\
SeqFFT~\cite{liu2023libero} & 22.4 & 74.7 & 26.7 & 95.3 & 27.7 & 94.6 & 25.6 & 88.2 \\
SeqLoRA~\cite{hu2021lora} & 21.4 & 71.6 & 26.1 & 90.8 & 27.3 & 89.2 & 24.9 & 83.9 \\
PackNet~\cite{mallya2018packnet} & 4.8 & 41.3 & 10.5 & 67.0 & 8.6 & 60.3 & 8.0 & 56.2 \\
CLARE~\cite{romer2026clare} & \sbest{71.3} & \sbest{0.1} & \sbest{89.2} & \textbf{$-$0.1} & \sbest{86.4} & \sbest{0.5} & \sbest{82.3} & \sbest{0.2} \\
\rowcolor{oursrow}
\textbf{\method{} (ours)} & \textbf{73.5} & \textbf{$-$0.2} & \textbf{91.3} & \sbest{0.0} & \textbf{88.7} & \textbf{$-$0.1} & \textbf{84.5} & \textbf{$-$0.1} \\
\bottomrule
\end{tabularx}

\end{table*}

\subsection{Experimental Setup}
\label{sec:setup}
\paragraph{Benchmarks and metrics.}
We use the LIBERO-Long, -Goal, and -Spatial suites~\cite{liu2023libero}, which test long-horizon chaining of subgoals, different goals in one scene, and different layouts of the same objects, each with ten tasks and about fifty demonstrations per task. Following CLARE~\cite{romer2026clare}, the policy is pretrained on LIBERO-90, learns the ten tasks of each suite in sequence from the demonstrations of the current task only, and is evaluated with 100 rollouts per task. We report AUC, our primary metric, which averages the success on each task over all stages after it is learned and thus rewards only skills that are both acquired and kept, and NBT, the average later drop in success (\cref{sec:supp-setup}). Both \method{} and our reproduced CLARE baseline use CLARE's autonomous adapter routing from the current input features, without oracle task IDs.

\paragraph{Baselines and implementation details.}
We compare with sequential full and LoRA fine-tuning (SeqFFT, SeqLoRA)~\cite{liu2023libero,hu2021lora}, parameter isolation with PackNet~\cite{mallya2018packnet}, the modular learner CLARE~\cite{romer2026clare}, and four methods that replay past data, ER~\cite{chaudhry2019tiny}, LOTUS~\cite{wan2024lotus}, DMPEL~\cite{lei2025dmpel}, and MLR~\cite{yu2026mlr}, which form a separate reference regime since \method{} never stores past data. We reproduce CLARE under the autonomous-routing protocol above, and results for the other baselines are taken from CLARE~\cite{romer2026clare}. \method{} uses CLARE's DiT decoder conditioned on DINOv2~\cite{oquab2023dinov2} and CLIP~\cite{radford2021clip} features, with adapters of $H=1024$ units on its condition projection, so the pool grows from 2,048 to 10,240 candidates over a suite and every deployed adapter has 3.16M parameters, identical to CLARE. \ser{} trains for 16K iterations, with the polarization weight $\lambda_p$ rising to 0.1 over the last 2K, and \fac{} refines for 4K updates and, when triggered, distills for another 4K; all hyperparameters are listed in \cref{sec:supp-setup}.

\subsection{Main Results}
\label{sec:main}

\begin{table}[t]
\caption{\textbf{Necessity of \ser{} and \fac{} (LIBERO-Long, \%).} Each module alone falls below CLARE; together they exceed it.}
\label{tab:abl-modules}

\centering\small
\setlength{\tabcolsep}{5pt}
\renewcommand{\arraystretch}{1.1}
\begin{tabularx}{\linewidth}{X*{2}{>{\centering\arraybackslash}p{1.35cm}}}
\toprule
Pipeline & AUC$\uparrow$ & Final SR$\uparrow$ \\
\midrule
CLARE (no reuse) & 71.3 & 71.3 \\
\ser{} only (no \fac{}) & 19.5 & 19.5 \\
\fac{} only (no past units) & 70.3 & 70.3 \\
\rowcolor{oursrow}\textbf{\ser{} $+$ \fac{} (\method{})} & \textbf{73.5} & \textbf{73.5} \\
\bottomrule
\end{tabularx}

\end{table}

\paragraph{Best learning and best retention, without replay.}
\method{} attains the highest AUC on every suite in \cref{tab:main}, 73.5 on Long, 91.3 on Goal, and 88.7 on Spatial, and the highest Mean AUC (84.5), together with the lowest Mean NBT ($-0.1$) of all methods evaluated on every suite. No baseline achieves both. Methods that update shared weights forget most of what they learn (Mean NBT from 56.2 to 88.2), so SeqFFT and SeqLoRA stay below 28 AUC on every suite despite learning each new task in turn. Methods that replay stored demonstrations forget less but learn less: their best AUC per suite is 60.5 on Long (ER), 78.0 on Goal (DMPEL), and 77.6 on Spatial (ER), their best Mean AUC is 71.4 (ER), and ER still forgets (Mean NBT 22.9). \method{} thus learns more and forgets less than every baseline while storing no past data.

\paragraph{Reuse turns the bank into a foundation.}
CLARE shares the policy, bank, selector, adapter size, and protocol of \method{} and differs only in training each adapter from scratch, so the comparison isolates the effect of reuse. Both forget almost nothing, with Mean NBT of 0.2 for CLARE and $-0.1$ for \method{}, yet \method{} raises AUC on every suite, from 71.3 to 73.5 on Long, 89.2 to 91.3 on Goal, and 86.4 to 88.7 on Spatial, and the gain holds under long-horizon chaining, goal changes in a shared scene, and spatial rearrangement alike. It also persists to the end of learning: after the last task, \method{} succeeds on 84.6\% of all learned tasks on average, against 82.2\% for CLARE (\cref{sec:final} of the supplementary material). The gain therefore comes from building each new skill on reactivated units, not from more capacity or less forgetting.

\subsection{Ablation Studies}
\label{sec:ablation}

For the ablations, we report AUC and the final-stage average success rate (Final SR), the mean success over all learned tasks after the last stage. AUC evaluates performance throughout learning, while Final SR assesses the policy deployed at the end of the sequence; its definition and results on all suites are given in \cref{sec:final} of the supplementary material. High routing accuracy and minimal forgetting can make AUC and Final SR numerically close. All ablations run on LIBERO-Long and change one design choice of \method{} at a time; every variant falls below the complete \method{} (73.5) on both metrics, and every variant except the one without polarization also falls below CLARE.

\paragraph{Necessity of \ser{} and \fac{}.}
\Cref{tab:abl-modules} tests whether either module suffices alone. Deploying the folded adapter directly after \ser{}, without \fac{}, reaches only 19.5 on both metrics. The kept units were scored jointly inside the expanded model, together with the readout and the gates of all other units, so folding removes the remainder $\boldsymbol{\rho}_k$ quantified by \cref{prop:gap}, and the reactivated units still carry input weights trained for other tasks. \fac{} repairs both, refining all units jointly and distilling the expanded model when the folding gap is large, and raises both metrics to 73.5. Conversely, \fac{} without reactivated units reaches only 70.3, below CLARE, so consolidation alone cannot replace reuse. \ser{} thus supplies the right units, and \fac{} turns them into a faithful policy.

\begin{table}[t]
\caption{\textbf{Effect of unit-level reactivation (LIBERO-Long, \%).} Reusing whole adapters falls below training from scratch.}
\label{tab:abl-units}

\centering\small
\setlength{\tabcolsep}{5pt}
\renewcommand{\arraystretch}{1.1}
\begin{tabularx}{\linewidth}{X*{2}{>{\centering\arraybackslash}p{1.35cm}}}
\toprule
Reuse granularity & AUC$\uparrow$ & Final SR$\uparrow$ \\
\midrule
CLARE (no reuse) & 71.3 & 71.3 \\
Whole adapters & 62.3 & 62.6 \\
\rowcolor{oursrow}\textbf{Individual units (\method{})} & \textbf{73.5} & \textbf{73.5} \\
\bottomrule
\end{tabularx}

\vspace{6pt}
\caption{\textbf{Effect of the gate budget (LIBERO-Long, \%).} Removing the budget causes the largest drop among the \ser{} variants.}
\label{tab:abl-budget}
\setlength{\tabcolsep}{5pt}
\renewcommand{\arraystretch}{1.1}
\begin{tabularx}{\linewidth}{X*{2}{>{\centering\arraybackslash}p{1.35cm}}}
\toprule
Gate budget & AUC$\uparrow$ & Final SR$\uparrow$ \\
\midrule
CLARE (no reuse) & 71.3 & 71.3 \\
No budget & 49.6 & 49.3 \\
\rowcolor{oursrow}\textbf{Fixed budget $H$ (\method{})} & \textbf{73.5} & \textbf{73.5} \\
\bottomrule
\end{tabularx}

\end{table}

\begin{figure*}[t]
\centering
\includegraphics[width=\textwidth]{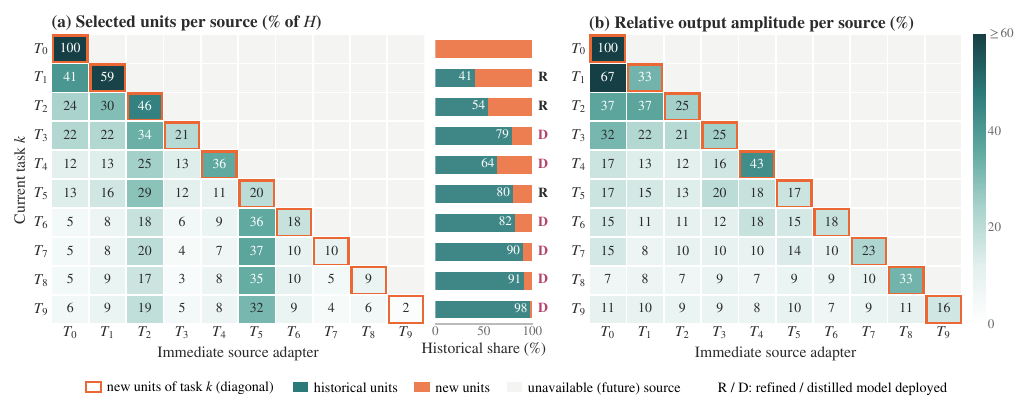}
\caption{\textbf{Sources of reactivated units on LIBERO-Long.} Selection draws on many past adapters at once. Row $k$ shows the $H$ units selected at task $T_k$ by source adapter; the outlined diagonal holds new units. (a)~Share of units per source, historical share, and deployed candidate (R: refined, D: distilled). (b)~Relative readout amplitude per source.}
\label{fig:sources}
\end{figure*}

\paragraph{Effect of Unit-Level Reactivation.}
\Cref{tab:abl-units} tests the granularity of reuse. The whole-adapter variant replaces the per-unit gates with gates on entire past adapters, which are combined intact with their own output weights, as in mixing-based learners (\cref{fig:teaser}b). It reaches 62.3 AUC and 62.6 Final SR, below not only \method{} but also CLARE, which reuses nothing. A whole adapter brings along every one of its units, including those that detect features irrelevant to the new task, whereas unit-level gates let the new task take only the features it needs, which \cref{fig:sources} shows are spread over many past adapters. Reuse at the module level is thus worse than no reuse, and sparse reactivation is what turns the bank into an asset.

\begin{figure}[t]
\centering
\includegraphics[width=\linewidth]{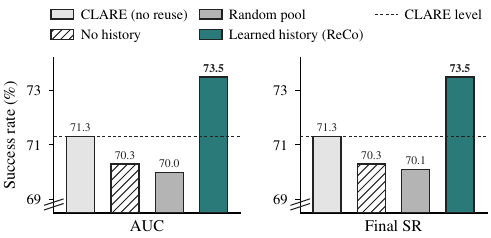}
\caption{\textbf{Role of learned historical units (LIBERO-Long).} Only learned history lifts AUC and Final SR above CLARE (dashed line); both controls change only the bank. Each panel has a cropped $y$-axis.}
\label{fig:abl-history}
\end{figure}

\paragraph{Role of Learned Historical Units.}
\Cref{fig:abl-history} asks whether \method{} benefits from what past units encode or merely from a larger pool and more training. Both controls keep \ser{} and \fac{} and change only the bank. Removing historical units gives 70.3 on both metrics, and a random pool of past adapters at matched size gives 70.0 AUC and 70.1 Final SR, both below CLARE (71.3), whereas learned history reaches 73.5. Since the random pool offers as many candidates and receives the same training as the learned bank, the gain comes from what past skills have learned, as the engram view of reuse predicts.

\paragraph{Effect of the Gate Budget.}
\Cref{tab:abl-budget} removes both the projection onto $\mathbf{1}^{\top}\mathbf{g}=H$ in \cref{eq:gate} and the penalty $\mathcal{L}_{\mathrm{bud}}$, so every gate can rise or fall independently. AUC drops to 49.6 and Final SR to 49.3, the lowest among the \ser{} variants. Without the budget, raising one gate no longer lowers the others, so units no longer compete for a fixed number of slots, and the gates are no longer kept on $\Delta_{P_k,H}$, whose vertices are exactly the subsets that folding can extract (\cref{prop:gates}). Competition under a fixed budget, the counterpart of neurons competing to join an engram, is therefore essential to \ser{}.

\begin{table}[t]
\caption{\textbf{Effect of learned gate allocation (LIBERO-Long, \%).} Uniform gates over the same pool fall below CLARE.}
\label{tab:abl-alloc}

\centering\small
\setlength{\tabcolsep}{5pt}
\renewcommand{\arraystretch}{1.1}
\begin{tabularx}{\linewidth}{X*{2}{>{\centering\arraybackslash}p{1.35cm}}}
\toprule
Gate allocation & AUC$\uparrow$ & Final SR$\uparrow$ \\
\midrule
CLARE (no reuse) & 71.3 & 71.3 \\
Uniform gates, random subset & 70.9 & 70.9 \\
\rowcolor{oursrow}\textbf{Learned gates (\method{})} & \textbf{73.5} & \textbf{73.5} \\
\bottomrule
\end{tabularx}

\end{table}

\paragraph{Effect of Learned Gate Allocation.}
\Cref{tab:abl-alloc} tests whether the gates must be learned. The uniform variant keeps the same candidate pool and the same \fac{}, but fixes every gate to $H/P_k$ and keeps a seeded random subset of $H$ units at folding. It reaches 70.9 on both metrics, below CLARE, whereas learned gates reach 73.5. Since the pool and the consolidation procedure are identical, the difference comes entirely from which units are retained: gates learned on held-out demonstrations keep the units that serve the new task beyond its training trajectories. Access to a rich pool is therefore not enough; learned, budgeted gates are what make reactivation pay off.

\paragraph{Effect of Polarization Regularization.}
\Cref{tab:abl-polar} removes the polarization loss $\mathcal{L}_{\mathrm{pol}}$, which pushes the annealed gates toward the vertices of $\Delta_{P_k,H}$ that folding keeps. \method{} then reaches 72.9 AUC and 72.3 Final SR instead of 73.5 on both, so polarization helps most at the end of the sequence. This is consistent with \cref{prop:gap}: near-binary gates leave a smaller remainder $\boldsymbol{\rho}_k$ for folding to discard.

\begin{table}[t]
\caption{\textbf{Effect of polarization regularization (LIBERO-Long, \%).} Polarizing the gates before folding improves both metrics.}
\label{tab:abl-polar}

\centering\small
\setlength{\tabcolsep}{5pt}
\renewcommand{\arraystretch}{1.1}
\begin{tabularx}{\linewidth}{X*{2}{>{\centering\arraybackslash}p{1.35cm}}}
\toprule
Polarization & AUC$\uparrow$ & Final SR$\uparrow$ \\
\midrule
CLARE (no reuse) & 71.3 & 71.3 \\
Without $\mathcal{L}_{\mathrm{pol}}$ & 72.9 & 72.3 \\
\rowcolor{oursrow}\textbf{With $\mathcal{L}_{\mathrm{pol}}$ (\method{})} & \textbf{73.5} & \textbf{73.5} \\
\bottomrule
\end{tabularx}

\end{table}

\paragraph{Analysis of Reactivated Units.}
\Cref{fig:sources} shows where the $H$ units kept by \ser{} for each task come from. Reactivation draws on many past skills at once: no past adapter supplies more than 41\% of any selection, and at $T_9$ every earlier adapter contributes, led by $T_5$ (32.1\%) and $T_2$ (19.3\%). This cross-adapter recombination is exactly what whole-adapter reuse cannot express (\cref{tab:abl-units}). A few units can also carry much of the output: at $T_1$, $T_0$ supplies 40.8\% of the units but 67.2\% of the readout amplitude (panel~b). Consolidation adapts as well: \fac{} deploys the refined model at $T_1$, $T_2$, and $T_5$ and the distilled model at the other six stages, including every stage from $T_6$ on, where folding drops the most candidates, so the folding gap and the replacement test choose the path per task.

\section{Conclusion}
\label{sec:conclusion}
This paper studied cumulative skill acquisition in continual VLA learning, where each new skill should build on all earlier ones without stored data and without enlarging the deployed policy.
\method{} addresses it by reactivating sparse units across a frozen adapter bank with \sername{} and consolidating them into one standard adapter with \facname{}, improving AUC over CLARE by 2.1 to 2.3 points on three LIBERO suites with near-zero forgetting and an identical 3.16M-parameter adapter.
Extending unit-level reactivation from adapters to the policy backbone, and to skill streams collected on real robots, is a promising step toward robots whose skills compound over a lifetime.

\clearpage
{\small
\bibliographystyle{ieeenat_fullname}
\bibliography{main}
}

\ifsupp
\clearpage
\twocolumn[{\centering\Large\bfseries Appendix\par\vspace{12pt}}]
\appendix
\setcounter{table}{0}\renewcommand{\thetable}{S\arabic{table}}
\setcounter{figure}{0}\renewcommand{\thefigure}{S\arabic{figure}}
\setcounter{equation}{0}\renewcommand{\theequation}{S\arabic{equation}}

\section{Proofs and Mathematical Properties}
\label{sec:supp-proofs}

\paragraph{Proof of \cref{prop:gates}.}
For $0<H<P_k$ the set $\Delta_{P_k,H}$ has nonempty relative interior, and the objective $f(\mathbf{g})=\boldsymbol{\alpha}^{\top}\mathbf{g}+\tau\sum_i\mathcal{H}(g_i)$ is strictly concave, so the maximizer is unique. Since $\mathcal{H}'(g)=\log\frac{1-g}{g}$ diverges at $0$ and $1$, the maximizer lies in the open box, and stationarity of the Lagrangian $f(\mathbf{g})+\eta(\mathbf{1}^{\top}\mathbf{g}-H)$ gives $\alpha_i+\tau\log\frac{1-g_i}{g_i}+\eta=0$, \ie, $g_i=\mathrm{sigmoid}((\alpha_i+\eta)/\tau)$. The map $\eta\mapsto\sum_i g_i$ is continuous and strictly increasing from $0$ to $P_k$, so exactly one $\eta$ meets the budget; it is the root found by Newton's method. As the sigmoid is increasing and $\eta$ is shared, $g_i>g_j$ if and only if $\alpha_i>\alpha_j$, so $\mathrm{TopH}(\mathbf{g})=\mathrm{TopH}(\boldsymbol{\alpha})$. As $\tau\to\infty$ the entropy term dominates and its maximizer on $\Delta_{P_k,H}$ is the uniform point $H/P_k$. As $\tau\to0$, $f$ tends to the linear objective $\boldsymbol{\alpha}^{\top}\mathbf{g}$, whose maximizer over $\Delta_{P_k,H}$ is the vertex selecting the $H$ largest logits when $\alpha_{(H)}>\alpha_{(H+1)}$; by uniqueness and continuity the smoothed maximizers converge to it. \hfill$\square$

\paragraph{Budgeted projection and negative cross-derivatives.}
Let $0<H<P_k$ and $\tau>0$, and consider the exact projection in \cref{eq:gate} where $S(\eta)=\sum_{i=1}^{P_k} g_i(\eta)=H$ with $g_i(\eta)=\mathrm{sigmoid}((\alpha_i+\eta)/\tau)\in(0,1)$. Because
\begin{equation}
\label{eq:supp-newton}
S'(\eta)=\frac{1}{\tau}\sum_{i=1}^{P_k} g_i(\eta)\big(1-g_i(\eta)\big)>0,
\end{equation}
Newton's method updates $\eta\leftarrow\eta-(S(\eta)-H)/S'(\eta)$. Differentiating the exact budget identity $\sum_{i=1}^{P_k} g_i(\alpha_i,\eta(\boldsymbol{\alpha}))=H$ with respect to $\alpha_j$ via the implicit function theorem gives
\begin{equation}
\label{eq:supp-eta-grad}
\frac{\partial\eta}{\partial\alpha_j}=-\frac{g_j(1-g_j)}{\sum_{m=1}^{P_k} g_m(1-g_m)}\in(-1,0),
\end{equation}
and hence the Jacobian of the exact gate map is
\begin{equation}
\label{eq:supp-cross-grad}
\frac{\partial g_i}{\partial\alpha_j}=\frac{1}{\tau}\,g_i(1-g_i)\!\left(\delta_{ij}-\frac{g_j(1-g_j)}{\sum_{m=1}^{P_k} g_m(1-g_m)}\right),
\end{equation}
where $\delta_{ij}$ is the Kronecker delta. Thus $\partial g_j/\partial\alpha_j>0$, whereas $\partial g_i/\partial\alpha_j<0$ for every $i\neq j$: under the exact projection, raising any single logit strictly increases its own gate while lowering every other gate. \ser{} implements this gate map with differentiable Newton iterations, with $\mathcal{L}_{\mathrm{bud}}$ penalizing numerical budget residuals.

\paragraph{Exactness of folding (\cref{eq:fold}).}
For the selected set $\mathcal{S}_k=\mathrm{TopH}(\mathbf{g})$ of size $H$, \cref{eq:fold} sets $\mathbf{D}_k\leftarrow\mathbf{D}_{\mathrm{pool}}[\mathcal{S}_k,:]$, $\mathbf{d}_k\leftarrow\mathbf{d}_{\mathrm{pool}}[\mathcal{S}_k]$, $\mathbf{u}_k\leftarrow\mathbf{b}_k$, and $\mathbf{U}_k\leftarrow\mathbf{R}_k[:,\mathcal{S}_k]\,\mathrm{diag}(\mathbf{g}_{\mathcal{S}_k}\oslash\mathbf{s}_{\mathcal{S}_k})$. Writing $h_i(\mathbf{c})=\sigma(\mathbf{D}_{\mathrm{pool}}[i,:]\mathbf{c}+d_{\mathrm{pool},i})$ for unit $i$ and $\phi_i(\mathbf{c})=h_i(\mathbf{c})/s_i$ from \cref{eq:pool}, the folded standard adapter evaluates, for every condition $\mathbf{c}$, to
\begin{equation}
\label{eq:supp-fold-id}
\begin{aligned}
A_k^{\mathrm{fold}}(\mathbf{c})
&=\mathbf{U}_k\,\mathbf{h}_{\mathcal{S}_k}(\mathbf{c})+\mathbf{u}_k
=\sum_{i\in\mathcal{S}_k}\mathbf{r}_i\frac{g_i}{s_i}h_i(\mathbf{c})+\mathbf{b}_k \\
&=\sum_{i\in\mathcal{S}_k}g_i\phi_i(\mathbf{c})\mathbf{r}_i+\mathbf{b}_k
=A_k^{\mathrm{exp}}(\mathbf{c})-\boldsymbol{\rho}_k(\mathbf{c}),
\end{aligned}
\end{equation}
where $\boldsymbol{\rho}_k(\mathbf{c})=\sum_{i\notin\mathcal{S}_k}g_i\phi_i(\mathbf{c})\mathbf{r}_i$. Both the selected gates $\mathbf{g}_{\mathcal{S}_k}$ and the scales $\mathbf{s}_{\mathcal{S}_k}$ are absorbed into $\mathbf{U}_k$ without approximation on $\mathcal{S}_k$, leaving $\boldsymbol{\rho}_k$ as the exact difference between $A_k^{\mathrm{fold}}$ and $A_k^{\mathrm{exp}}$.

\paragraph{Proof of \cref{prop:gap}.}
We use the local linearization and readout-stationarity assumptions of \cref{prop:gap}. Write $\mathbf{e}=v_\theta(\cdot;A_k^{\mathrm{exp}})-(\mathbf{a}-\boldsymbol{\epsilon})$ and let $\mathbf{J}$ be the policy Jacobian at $A_k^{\mathrm{exp}}$. For an adapter perturbation $\Delta A$, define the linearized loss
\begin{equation}
\widetilde{\mathcal{L}}(\Delta A)
=\mathbb{E}\|\mathbf{e}+\mathbf{J}\Delta A\|_2^2.
\end{equation}
The exact folding identity in \cref{eq:supp-fold-id} gives $\Delta A=-\boldsymbol{\rho}_k$, and hence
\begin{equation}
\label{eq:supp-gap-expand}
\begin{aligned}
\widetilde{\mathcal{L}}(-\boldsymbol{\rho}_k)
&=\mathcal{L}_{\mathrm{FM}}(A_k^{\mathrm{exp}})
-2\,\mathbb{E}\langle\mathbf{e},\mathbf{J}\boldsymbol{\rho}_k\rangle\\
&\quad+\mathbb{E}\|\mathbf{J}\boldsymbol{\rho}_k\|_2^2.
\end{aligned}
\end{equation}
Under the assumed stationarity of the unregularized flow-matching loss, $\partial\mathcal{L}_{\mathrm{FM}}/\partial\mathbf{r}_i=2\,\mathbb{E}[g_i\phi_i\mathbf{J}^{\top}\mathbf{e}]=\mathbf{0}$. The cross term is a weighted sum of these gradients for the dropped units and vanishes, yielding the loss expression in \cref{eq:prop-gap} within the linearized model. For a kept unit $j$, $\mathbf{u}_j=\mathbf{r}_jg_j/s_j$, and its linearized gradient is $2\,\mathbb{E}[h_j\mathbf{J}^{\top}(\mathbf{e}-\mathbf{J}\boldsymbol{\rho}_k)]$. Stationarity cancels the first term, leaving $-2\,\mathbb{E}[h_j\mathbf{J}^{\top}\mathbf{J}\boldsymbol{\rho}_k]$. \hfill$\square$

The analysis uses $\mathcal{D}_k^{\mathrm{fit}}$ and omits the readout regularizer as in \cref{prop:gap}. FAC measures $\kappa_k$ directly on held-out $\mathcal{D}_k^{\mathrm{rec}}$ to assess folding fidelity.

\section{Experimental Details}
\label{sec:supp-setup}
\paragraph{Metrics.}
Following CLARE~\cite{romer2026clare}, let $r_{j,i}$ denote the success rate (\%) on task $\mathcal{T}_i$ after training through stage $j$, where $0\leq i\leq j<N$ and $N=10$ for each suite. The diagonal $r_{i,i}$ measures performance immediately after acquiring task $i$; later entries $r_{j,i}$ measure how that skill is retained. We compute
\begin{equation}
\label{eq:metrics}
\begin{aligned}
\mathrm{AUC}&=\frac{1}{N}\sum_{i=0}^{N-1}\frac{1}{N-i}\sum_{j=i}^{N-1}r_{j,i},\\
\mathrm{NBT}&=\frac{1}{N-1}\sum_{i=0}^{N-2}\frac{1}{N-1-i}\sum_{j=i+1}^{N-1}(r_{i,i}-r_{j,i}).
\end{aligned}
\end{equation}
AUC first averages each task's success over the stages from its acquisition onward, then averages equally across tasks. It rewards skills that are both acquired and maintained throughout the sequence. NBT averages each task's subsequent drop relative to $r_{i,i}$, excluding the final task because it has no later stage. Positive NBT indicates forgetting, zero indicates no average drop, and negative NBT indicates improvement on earlier tasks; lower is better. AUC is reported as a percentage and NBT in percentage points. Mean in the main table is the arithmetic average across the three suites; Final SR is defined in \cref{sec:final}.

\paragraph{Evaluation protocol.}
After each stage $j$, we evaluate all tasks $\mathcal{T}_0,\ldots,\mathcal{T}_j$ with 100 closed-loop rollouts per task under different initial object configurations, following CLARE~\cite{romer2026clare}. Each episode provides camera observations, robot state, and the task's natural-language instruction. Both ReCo and our reproduced CLARE baseline use CLARE's autonomous router: autoencoder discriminators score the current input features by reconstruction error, and the adapter linked to the lowest-error discriminator is activated. No oracle task ID is supplied for adapter selection.

\paragraph{Hyperparameters.}
The policy is CLARE's DiT decoder with six blocks of width 512, conditioned on DINOv2~\cite{oquab2023dinov2} and CLIP~\cite{radford2021clip} features. Adapters act on its condition projection ($d_c=2576$, $d_z=512$) with $H=1024$ units.
\ser{} runs $T_{\mathrm{SER}}=$ 16K iterations, of which every $r=4$th is a gate step on ten held-out trajectories; $\tau$ decays from 1 to 0.2 and $\lambda_p$ rises to 0.1 over the last 2K iterations, with $\lambda_b=1$ and $\lambda_r=0.01$.
\fac{} computes $\kappa_k$ and the replacement test on eight probe batches, refines for 4K updates, and, if $\kappa_k>\delta_{\mathrm{trig}}=1.15$, distills for another 4K updates with $\lambda_{\mathrm{KD}}=0.5$ and $\delta_{\mathrm{keep}}=0.98$.
We use Adam with learning rate $2\times10^{-4}$, batch size 32, and a cosine schedule with 500 warm-up steps; CLARE is run with its original configuration.

\section{Performance After the Full Task Sequence}
\label{sec:final}

For a sequence of $N$ tasks, the final-stage average success rate is
\begin{equation}
\label{eq:final-sr}
\mathrm{Final\,SR}=\frac{1}{N}\sum_{i=0}^{N-1}r_{N-1,i},
\end{equation}
which averages success over all learned tasks after the final training stage $T_{N-1}$.

\begin{table}[!htbp]
\caption{\textbf{Final-stage average success rate on three LIBERO suites.} After all ten tasks, \method{} outperforms CLARE on every suite (mean success \% after $T_9$, \cref{eq:final-sr}).}
\label{tab:final}

\centering
\small
\setlength{\tabcolsep}{4pt}
\renewcommand{\arraystretch}{1.03}
\begin{tabularx}{\linewidth}{X*{4}{>{\centering\arraybackslash}p{0.95cm}}}
\toprule
Method & Long & Goal & Spatial & Mean \\
\midrule
CLARE~\cite{romer2026clare} & 71.3 & 89.1 & 86.1 & 82.2 \\
\rowcolor{oursrow}
\textbf{\method{} (ours)} & \textbf{73.5} & \textbf{91.5} & \textbf{88.9} & \textbf{84.6} \\
$\Delta$ vs.\ CLARE & \pos{2.2} & \pos{2.4} & \pos{2.8} & \pos{2.4} \\
\bottomrule
\end{tabularx}

\vspace{-4pt}
\end{table}

\Cref{tab:final} shows that \method{} reaches 73.5\%, 91.5\%, and 88.9\% on LIBERO-Long, -Goal, and -Spatial, compared with 71.3\%, 89.1\%, and 86.1\% for CLARE, averaging 84.6\% versus 82.2\% ($+2.4$ points). The improvements span long-horizon chaining, goal changes, and spatial rearrangements. Together with the main AUC results, these final-stage numbers confirm that the gains of \method{} hold both over the course of learning and in the final set of retained skills, with the same 3.16M-parameter adapter per task.

\section{Training Algorithm}
\label{sec:supp-algorithm}
\Cref{alg:reco} gives the training procedure. The folding gap is measured before refinement and determines whether distillation is attempted. Deployment requires a separate replacement test, so triggering distillation does not imply selecting the distilled adapter. On LIBERO-Long, the refined adapter is selected at $T_1$, $T_2$, and $T_5$, and the distilled adapter at the other six stages (\cref{fig:sources} in the main paper).

\begin{algorithm}[!t]
\caption{Training stage $k$ of \method{}}
\label{alg:reco}
\small
\begin{algorithmic}[1]
\Require frozen policy, bank $\mathcal{B}_{k-1}$, demonstrations $\mathcal{D}_k$, width $H$
\Ensure deployed adapter $A_k$ and bank $\mathcal{B}_k$
\Statex \hspace{-\algorithmicindent}\textcolor{sercol}{\textbf{\sername{}}}
\State Split $\mathcal{D}_k$ by trajectory into $\mathcal{D}_k^{\mathrm{fit}}$ and $\mathcal{D}_k^{\mathrm{rec}}$
\State Build the pool $\boldsymbol{\phi}_k$ and its scales $\mathbf{s}$ \hfill\cref{eq:pool}
\For{$t=1,\ldots,T_{\mathrm{SER}}$}
  \If{$t\bmod r=0$} update $\boldsymbol{\alpha}$ with $\mathcal{L}_{\mathrm{SER}}^{\mathrm{rec}}$ \Comment{gate step}
  \Else\ update $\mathbf{R}_k,\mathbf{b}_k,\mathbf{h}_k$ with $\mathcal{L}_{\mathrm{SER}}^{\mathrm{fit}}$ \Comment{fit step}
  \EndIf
\EndFor
\State Fold $\mathcal{S}_k=\mathrm{TopH}(\mathbf{g})$ into $A_k^{\mathrm{fold}}$ \hfill\cref{eq:fold}
\Statex \hspace{-\algorithmicindent}\textcolor{faccol}{\textbf{\facname{}}}
\State Measure the folding gap $\kappa_k$ \hfill\cref{eq:gap}
\State Refine $A_k^{\mathrm{fold}}$ into $A_k^{\mathrm{ref}}$;\ \ $A_k\gets A_k^{\mathrm{ref}}$ \Comment{default}
\If{$\kappa_k>\delta_{\mathrm{trig}}$} \Comment{distillation trigger}
  \State Train $A_k^{\mathrm{dist}}$ with $\mathcal{L}_{\mathrm{dist}}$ on $\mathcal{D}_k$ \hfill\cref{eq:kd}
  \If{$\ell_{\mathrm{dist}}<\delta_{\mathrm{keep}}\,\ell_{\mathrm{ref}}$} $A_k\gets A_k^{\mathrm{dist}}$ \Comment{replacement}
  \EndIf
\EndIf
\State $\mathcal{B}_k\gets\mathcal{B}_{k-1}\cup\{A_k\}$; discard $A_k^{\mathrm{exp}}$, $\mathbf{g}$, and $\mathbf{R}_k$
\end{algorithmic}
\end{algorithm}

\FloatBarrier

\fi

\end{document}